\documentclass[journal,10pt]{IEEEtran}
\usepackage{mathptmx}            
\usepackage[T1]{fontenc}
\usepackage{amsmath,amssymb}
\usepackage{graphicx}
\usepackage{booktabs}
\usepackage{multirow}
\usepackage{array}
\usepackage[table]{xcolor}
\usepackage{cite}
\usepackage{algorithm}
\usepackage{algpseudocode}
\usepackage{tikz}
\usetikzlibrary{arrows.meta,positioning,fit,backgrounds,calc,shapes.misc}
\usepackage{stfloats}
\usepackage{url}
\usepackage{caption}
\usepackage[hidelinks]{hyperref}

\newcommand{\pfeas}{P_{\mathrm{feas}}}
\definecolor{ours}{HTML}{C0392B}
\definecolor{safe}{HTML}{FADBD8}
\definecolor{gitbo}{HTML}{D6EAF8}
\definecolor{sim}{HTML}{E8F8F5}
\definecolor{grey}{HTML}{F2F3F4}
\newcolumntype{L}[1]{>{\raggedright\arraybackslash}p{#1}}

\begin{document}

\title{Safety-Aware Multi-Objective GIT-BO for\\ High-Dimensional Treatment-Protocol Optimization}

\author{Aidos~Taiyr, Ramazan~Nabidolla, and Hari~Mohan~Rai%
\thanks{The authors are with the Department of Computer Science, School of Computing and Artificial
Intelligence, Nazarbayev University, Astana, Kazakhstan (e-mail: aidos.taiyr@nu.edu.kz;
ramazan.nabidolla@nu.edu.kz; hari.rai@nu.edu.kz).}}

\maketitle

\begin{abstract}
Insulin-pump settings for type~1 diabetes are tuned by slow trial and error, and a wrong setting can cause
hypoglycaemia. We treat the tuning of 32 pump settings as a constrained two-objective black-box problem:
maximise time in range, minimise glycaemic variability, and keep time below range at or under 4\%. Our
method, SAMO-GIT-BO, extends GIT-BO, a high-dimensional Bayesian optimiser built on the tabular foundation
model TabPFN~v2, with Chebyshev scalarisation, a subspace from both objectives, and a TabPFN safety
classifier that weights and filters candidates. In the simglucose simulator (three virtual adults, five
seeds each), SAMO-GIT-BO makes $4.5 \pm 1.4$ unsafe evaluations per 100-step run against $16.0 \pm 5.1$ for
unconstrained GIT-BO, a 3.6-fold reduction ($p_{\text{Holm}} < 0.001$) at the same hypervolume. The GP
baselines qNEHVI and qParEGO remain stronger at this dimension. As a classifier, the TabPFN safety model
reaches ROC--AUC $0.941 \pm 0.036$ on unseen patients and is the best of five models with 20--100 training
points, but at a 0.5 threshold it still misses 42\% of unsafe protocols (mean over the three held-out
patients). All results come from simulation.
\end{abstract}


\section{Introduction}
\IEEEPARstart{M}{illions} of people live with type~1 diabetes (T1D), and many of them use an insulin pump.
The pump delivers a slow background (basal) dose that changes hour by hour, plus a bolus at each meal computed
from two further settings: the carbohydrate ratio (grams of carbohydrate covered by one unit of insulin) and the
correction factor (how far one unit lowers glucose). A full schedule has dozens of numbers. Clinicians tune it
by changing a few settings, waiting days for new glucose data and repeating. Every trial is slow, and an
aggressive setting can push glucose below 70~mg/dL, which is dangerous.

Bayesian optimisation (BO)~\cite{shahriari2016} finds good inputs to an expensive black-box function in
few evaluations by fitting a probabilistic surrogate model and choosing each next trial with an acquisition
function, which makes it a natural fit for pump tuning. This problem, however, is at once \emph{high-dimensional} (32 settings), \emph{two-objective} (more
time in range, less variability) and \emph{safety-constrained}, and unsafe trials should be rare
\emph{during} the search. Constrained multi-objective BO with Gaussian processes (GPs), such as
qNEHVI~\cite{daulton2021qnehvi} and qParEGO~\cite{knowles2006parego}, handles the last two but GPs struggle as
dimension grows. GIT-BO~\cite{yu2026gitbo} scales to hundreds of dimensions with the tabular foundation model
TabPFN~v2~\cite{hollmann2025tabpfn} as surrogate: TabPFN predicts by in-context learning with no
retraining, and GIT-BO searches a low-dimensional subspace built from the gradients of TabPFN's own
predictions. It is, however, single-objective and unconstrained, and its authors list constrained
multi-objective BO as future work.

\textbf{Objectives.} We ask whether GIT-BO's foundation-model surrogate can also learn \emph{which inputs
are unsafe}, and whether using that prediction reduces unsafe trials without lowering optimisation quality.
Concretely, we aimed to (i)~extend GIT-BO to two objectives; (ii)~add a learned safety classifier to the
acquisition; (iii)~compare the result fairly with standard methods on three virtual patients; and
(iv)~evaluate the safety classifier as a machine-learning model in its own right, with hold-out and
cross-validation. Our contributions are:
\begin{itemize}
\item \textbf{SAMO-GIT-BO}: GIT-BO with Chebyshev scalarisation, a subspace from the gradients of both
objectives, and a TabPFN safety classifier that weights and filters candidates (Section~\ref{sec:method}).
\item A reproducible 32-dimensional insulin-protocol benchmark in simglucose~\cite{xie2018simglucose}, with a
scenario designed so that the safety constraint binds and protocols cannot overfit one day
(Section~\ref{sec:impl}).
\item A comparison with four baselines and three ablations over 189 runs with pre-registered paired tests
(Section~\ref{sec:results}): unsafe evaluations fall 3.6-fold relative to unconstrained GIT-BO at equal
hypervolume, but the GP baselines are not matched.
\item An evaluation of the safety classifier on held-out patients against six classical classifiers with
grouped cross-validation (Section~\ref{sec:clf}).
\end{itemize}
We also report negative results: the hard filter adds little beyond the probability weighting, the
per-objective subspace variant makes no difference, the GP baselines remain stronger at $D = 32$, and on a
synthetic benchmark whose optimum lies away from the centre of the box the GIT-BO family does not improve on
its starting point.

\section{Background and Related Work}
\label{sec:related}
\subsection{Bayesian Optimisation}
Bayesian optimisation keeps a surrogate of the objective, usually a GP~\cite{rasmussen2006}, and
picks each next input with an acquisition function such as the upper confidence bound
$\mu(\mathbf{x}) + \beta\sigma(\mathbf{x})$~\cite{srinivas2010}, trading a high predicted value against
uncertainty~\cite{snoek2012}.

\subsection{High-Dimensional BO}
GPs need many observations to learn a kernel in high dimension, and their cost grows cubically with the number
of observations. High-dimensional methods therefore assume structure: random embeddings (REMBO~\cite{wang2016rembo}), trust regions
(TuRBO~\cite{eriksson2019turbo}), sparse priors (SAASBO~\cite{eriksson2021saasbo}) or nested subspaces
(BAxUS~\cite{papenmeier2022baxus}). GIT-BO~\cite{yu2026gitbo} instead uses TabPFN, a transformer pretrained on
synthetic tables to predict in one forward pass with no retraining~\cite{muller2022pfn,hollmann2023tabpfn}. It
backpropagates through TabPFN to get the gradients of the predictive mean, and searches the span of the top
eigenvectors of their outer-product matrix, an active subspace~\cite{constantine2015}. It beat SAASBO, TuRBO
and BAxUS up to 500 dimensions, for one objective without constraints.

\subsection{Multi-Objective, Constrained and Safe BO}
Several objectives give a Pareto front, scored by its
hypervolume~\cite{zitzler1999}. ParEGO~\cite{knowles2006parego} scalarises with random Chebyshev weights;
qNEHVI~\cite{daulton2020qehvi,daulton2021qnehvi} maximises expected hypervolume improvement. Constraints are
usually a separate GP whose probability of feasibility multiplies the acquisition~\cite{gardner2014}, and
SCBO~\cite{eriksson2021scbo} scales this with trust regions. These methods penalise infeasible points but do
not avoid evaluating them; SafeOpt~\cite{sui2015safeopt,berkenkamp2023} does, with guarantees, but only in
few dimensions (Table~\ref{tab:related}).

\subsection{Simulation of Type 1 Diabetes}
The UVA/Padova simulator~\cite{dallaman2014} was accepted by the U.S. FDA in place of
animal trials for insulin-dosing algorithms~\cite{kovatchev2009}; simglucose implements its 2008 version.
Outcomes use the consensus metrics~\cite{battelino2019}: time in range (TIR, 70--180~mg/dL), time below range
(TBR, $<$70~mg/dL, target $<$4\%) and the coefficient of variation (CV).

\begin{table}[!t]
\caption{BO Approaches Relevant to Safe, Multi-Objective, High-Dimensional Search}
\label{tab:related}
\centering
\footnotesize
\setlength{\tabcolsep}{2.2pt}
\begin{tabular}{@{}lccccc@{}}
\toprule
Method & Ref. & Objectives & Safety & High dim. & Surrogate\\
\midrule
qNEHVI & \cite{daulton2021qnehvi} & many & GP constraint & moderate & GP\\
qParEGO & \cite{knowles2006parego} & many & GP constraint & moderate & GP\\
SafeOpt & \cite{sui2015safeopt} & one & safe set & no & GP\\
SCBO & \cite{eriksson2021scbo} & one & GP constraint & yes & GP\\
GIT-BO & \cite{yu2026gitbo} & one & no & yes & TabPFN\\
\rowcolor{safe} SAMO-GIT-BO & ours & two & classifier + filter & yes & TabPFN\\
\bottomrule
\end{tabular}
\end{table}

\section{Method}
\label{sec:method}

\subsection{Problem Formulation}
A protocol $\mathbf{x} \in [0,1]^{32}$ holds 24 hourly basal rates and a carbohydrate ratio and correction
factor for each of four six-hour blocks; each setting is $\theta_i^{\text{default}}(0.5 + x_i)$, so
$\mathbf{x} = 0.5\cdot\mathbf{1}$ is the patient's default. One evaluation simulates three days. We solve
\begin{equation}
\max_{\mathbf{x}} \big(f_1(\mathbf{x}),\, -f_2(\mathbf{x})\big)
\quad \text{s.t.}\quad c(\mathbf{x}) \le \tau = 0.04,
\label{eq:problem}
\end{equation}
with $f_1$ = TIR, $f_2$ = CV and $c$ = TBR; a protocol with $c > \tau$ is \emph{unsafe}. The budget is 120
evaluations.

\subsection{Base Method and Our Additions}
\textbf{GIT-BO.} TabPFN is conditioned on the observations, and the gradients $\mathbf{g}_j =
\nabla\mu(\mathbf{x}_j)$ give $\mathbf{H} = \frac1n\sum_j\mathbf{g}_j\mathbf{g}_j^\top$, whose top $r = 10$
eigenvectors $\mathbf{V}_r$ define the candidates
\begin{equation}
\mathbf{x}^{(k)} = \operatorname{clip}_{[0,1]}\big(\bar{\mathbf{x}} + \mathbf{V}_r\mathbf{z}^{(k)}\big),
\qquad \mathbf{z}^{(k)} \sim \mathcal{U}([-s, s]^r),
\label{eq:cand}
\end{equation}
$m = 5{,}000$ of them around the centroid $\bar{\mathbf{x}}$. The best by UCB, $\mu(\mathbf{x}) + \beta\sigma(\mathbf{x})$ with $\beta = 2.33$, is
evaluated. The eigenvectors span the directions along which TabPFN's prediction changes most, so the search
concentrates on the few directions that matter. The GIT-BO paper states $s = 1$, while its released code uses
$s = 0.2$; we run both.

\textbf{A1 -- Two objectives.} Each iteration draws simplex weights $\mathbf{w}$ and scalarises the
normalised objectives with the augmented Chebyshev function~\cite{knowles2006parego}
\begin{equation}
g_{\mathbf{w}}(\mathbf{x}) = \min_k w_k\tilde f_k(\mathbf{x}) + \rho\textstyle\sum_k w_k\tilde f_k(\mathbf{x}),
\quad \rho = 0.05 .
\label{eq:cheb}
\end{equation}
Over many iterations the random weights steer the search to different parts of the Pareto front. This is the
scalarisation of the qParEGO baseline, so the two differ only in how they search.

\textbf{D1 -- Subspace from both objectives.} With $\mathbf{G}_k$ the gradient matrix of objective $k$'s
TabPFN regressor, we stack both with equal weight:
\begin{equation}
\mathbf{H} = \tfrac{1}{2}\textstyle\sum_{k=1}^{2}\mathbf{G}_k^\top\mathbf{G}_k/\lVert\mathbf{G}_k\rVert_F^2 .
\label{eq:subspace}
\end{equation}
Normalising each matrix stops the objective with larger units from owning the subspace. Variant V1
instead builds one subspace per objective and draws half of the candidates from each.

\textbf{A2 -- Probabilistic safety.} A TabPFN \emph{classifier} on the labels $\mathbb{1}[c_j \le \tau]$
gives $\pfeas(\mathbf{x})$, the probability that a protocol is safe, which weights a shifted UCB:
\begin{equation}
\alpha(\mathbf{x}) = \big(\mathrm{UCB}_g(\mathbf{x}) - \min_{k}\mathrm{UCB}_g(\mathbf{x}^{(k)}) +
\varepsilon\big)\,\pfeas(\mathbf{x}).
\label{eq:acq}
\end{equation}
The shift makes $\alpha \ge 0$, so a candidate with $\pfeas = 0$ always scores zero, even when every UCB
value is negative; with $\pfeas = 1$ the ranking is plain UCB.

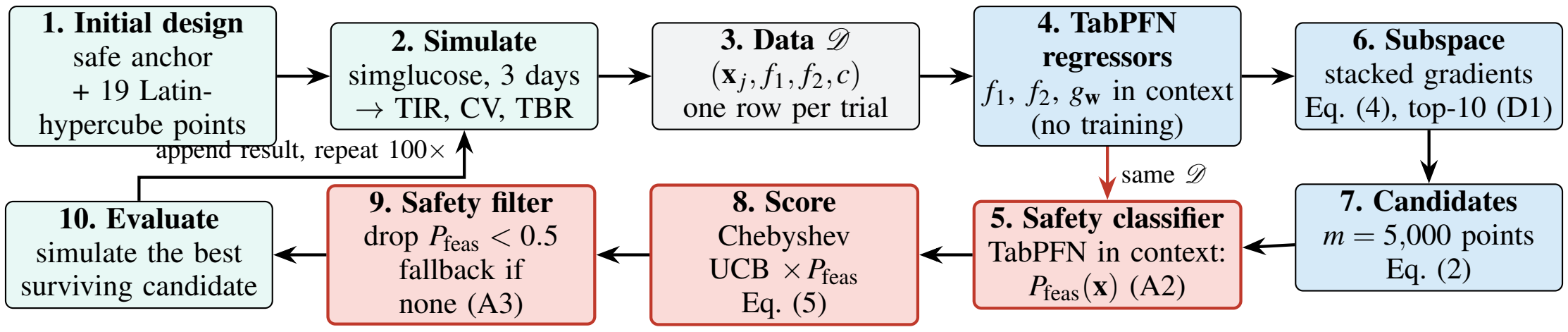
\begin{figure*}[!t]
\centering
\begin{tikzpicture}[
  font=\footnotesize, >={Stealth[length=2.2mm]}, node distance=4mm and 5mm,
  box/.style={draw, rounded corners=2pt, align=center, minimum height=10mm, text width=24mm, inner sep=1.5pt},
  gb/.style={box, fill=gitbo}, sb/.style={box, fill=safe, draw=ours, thick}, mb/.style={box, fill=sim},
  ar/.style={->, thick}]
\node[mb] (init) {\textbf{1. Initial design}\\safe anchor + 19 Latin-hypercube points};
\node[mb, right=of init] (sim) {\textbf{2. Simulate}\\simglucose, 3 days\\$\to$ TIR, CV, TBR};
\node[box, fill=grey, right=of sim] (data) {\textbf{3. Data} $\mathcal{D}$\\$(\mathbf{x}_j, f_1, f_2, c)$\\one row per trial};
\node[gb, right=of data] (fit) {\textbf{4. TabPFN regressors}\\$f_1$, $f_2$, $g_{\mathbf{w}}$ in context\\(no training)};
\node[sb, below=5mm of fit] (clf) {\textbf{5. Safety classifier}\\TabPFN in context:\\$\pfeas(\mathbf{x})$ (A2)};
\node[gb, right=of fit] (sub) {\textbf{6. Subspace}\\stacked gradients\\Eq.~(\ref{eq:subspace}), top-10 (D1)};
\node[gb, below=5mm of sub] (cand) {\textbf{7. Candidates}\\$m = 5{,}000$ points\\Eq.~(\ref{eq:cand})};
\node[sb, left=of clf] (acq) {\textbf{8. Score}\\Chebyshev UCB $\times\,\pfeas$\\Eq.~(\ref{eq:acq})};
\node[sb, left=of acq] (filt) {\textbf{9. Safety filter}\\drop $\pfeas < 0.5$\\fallback if none (A3)};
\node[mb, left=of filt] (next) {\textbf{10. Evaluate}\\simulate the best\\surviving candidate};
\draw[ar] (init) -- (sim);
\draw[ar] (sim) -- (data);
\draw[ar] (data) -- (fit);
\draw[ar] (fit) -- (sub);
\draw[ar] (sub) -- (cand);
\draw[ar] (cand) -- (clf);
\draw[ar, ours] (fit) -- node[right, font=\scriptsize, text=black]{same $\mathcal{D}$} (clf);
\draw[ar] (clf) -- (acq);
\draw[ar] (acq) -- (filt);
\draw[ar] (filt) -- (next);
\draw[ar] (next.north) -- ++(0,2.2mm) -| node[pos=0.25, above, font=\scriptsize]{append result, repeat 100$\times$} (sim.south);
\end{tikzpicture}
\caption{Proposed methodology: one SAMO-GIT-BO run (one patient, one seed). Blue: GIT-BO extended to two
objectives (A1, D1); red: safety additions (A2, A3); green: simulator steps.}
\label{fig:workflow}
\end{figure*}

\textbf{A3 -- Hard filter.} Candidates with $\pfeas < \delta = 0.5$ are refused; if none remain, a
known-safe fallback protocol is evaluated (Section~\ref{sec:setup}). The threshold, ``more likely safe
than not'', was fixed before any run and not tuned. Fig.~\ref{fig:workflow} shows one iteration.

\subsection{Evaluation Methodology}
\label{sec:evalmethod}
\textbf{Optimisation.} Each run is scored by (i) the final hypervolume of its \emph{safe} points,
\begin{equation}
\mathrm{HV} = \lambda\Big(\textstyle\bigcup_{j:\,c_j\le\tau}\,[\mathbf{r}, (f_{1,j}, -f_{2,j})]\Big),
\label{eq:hv}
\end{equation}
where $\lambda$ is area, against a
per-patient reference point $\mathbf{r}$ fixed in advance (the default protocol's TIR and CV made 10\% worse),
and (ii) the number of unsafe evaluations among the 100 the method chose. We report mean $\pm$ std over 15 runs
(3 patients $\times$ 5 seeds) and use two-sided exact paired Wilcoxon tests~\cite{wilcoxon1945} with Holm
correction~\cite{holm1979} over 14 tests fixed before the analysis. A specification was written before
any code, and every later change was logged as a dated amendment before any run under it.

\textbf{Safety classifier.} We also evaluate the classifier directly: from the 32 settings, predict whether
a protocol is unsafe (positive class). TabPFN~v2 is compared with a GP classifier, logistic regression,
$k$NN, Gaussian naive Bayes, a random forest~\cite{breiman2001} and an MLP. At threshold 0.5 we report
accuracy, precision $=\frac{TP}{TP+FP}$, recall $=\frac{TP}{TP+FN}$, $F_1$ and balanced accuracy
$=\frac12\big(\frac{TP}{TP+FN}+\frac{TN}{TN+FP}\big)$, plus the threshold-free ROC--AUC and PR--AUC. Only 7.5\% of protocols are unsafe, so PR--AUC~\cite{saito2015pr}, balanced accuracy and unsafe
recall matter most: a missed unsafe protocol is the clinically costly error.

\textbf{Cross-validation strategy.} Protocols from one BO run are near-duplicates, so a random split would
put almost the same protocol in training and test data and inflate every score. Every split is therefore
\emph{grouped}: (i)~\textbf{held-out patient}, or leave-one-patient-out (LOPO): train on two patients (the
\emph{development} set), test on the third, three times, so no patient is in both; (ii)~5-fold CV on the
development set, grouped by run (15 folds over the three rotations); (iii)~an 80/20 train--test split and a 5-fold CV over all data, both grouped by run (here the
features also include the patient, one-hot encoded, since every patient appears in training); (iv)~a small-data protocol mirroring BO: train on the first $n$ evaluations of one run,
test on its later ones.

\section{Implementation and System Design}
\label{sec:impl}

\subsection{System Architecture and Algorithm}
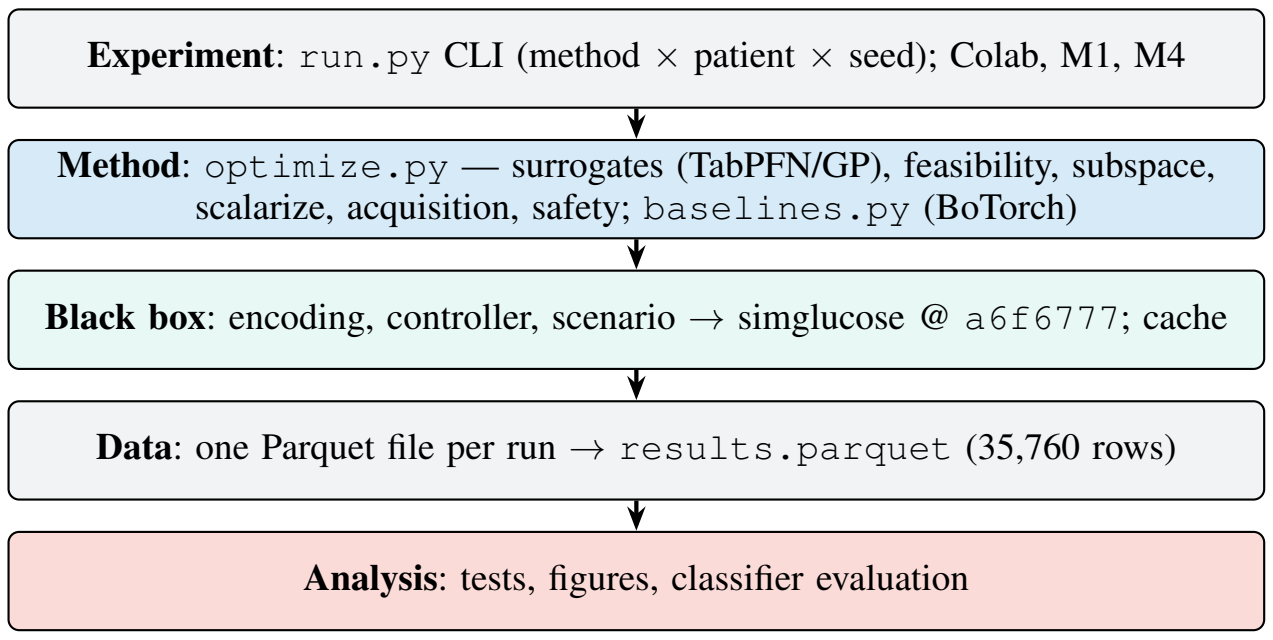
\begin{figure}[!t]
\centering
\begin{tikzpicture}[font=\scriptsize, >={Stealth[length=1.6mm]},
  layer/.style={draw, rounded corners=2pt, text width=82mm, minimum height=6.5mm, align=center, inner sep=1.5pt},
  ar/.style={->, thick}]
\node[layer, fill=grey] (exp) {\textbf{Experiment}: \texttt{run.py} CLI (method $\times$ patient $\times$ seed); Colab, M1, M4};
\node[layer, fill=gitbo, below=2mm of exp] (meth) {\textbf{Method}: \texttt{optimize.py} --- surrogates (TabPFN/GP), feasibility, subspace,\\
scalarize, acquisition, safety; \texttt{baselines.py} (BoTorch)};
\node[layer, fill=sim, below=2mm of meth] (bb) {\textbf{Black box}: encoding, controller, scenario $\to$ simglucose @ \texttt{a6f6777}; cache};
\node[layer, fill=grey, below=2mm of bb] (data) {\textbf{Data}: one Parquet file per run $\to$ \texttt{results.parquet} (35,760 rows)};
\node[layer, fill=safe, below=2mm of data] (ana) {\textbf{Analysis}: tests, figures, classifier evaluation};
\draw[ar] (exp) -- (meth); \draw[ar] (meth) -- (bb); \draw[ar] (bb) -- (data); \draw[ar] (data) -- (ana);
\end{tikzpicture}
\caption{System architecture. Each layer only calls the one below it.}
\label{fig:arch}
\end{figure}

The code is a Python package (\texttt{gitbo}) whose command-line entry point runs one (method, patient, seed)
and appends one row per evaluation to that run's Parquet file (Fig.~\ref{fig:arch}). The simulator sits behind
a cache keyed by simulator commit and scenario, TabPFN and GP models share one surrogate interface, and every
random choice at iteration $i$ is seeded from (seed, method, $i$), so interrupted runs resume identically.
Because the cache key includes the simulator commit and scenario, a change to either can never silently reuse
stale results, and the GP ablation is a configuration change rather than separate code.
Algorithm~\ref{alg:samo} lists one run; with $\pfeas \equiv 1$ it reduces to our \emph{GIT-BO-scalarized}
baseline.

\begin{algorithm}[!t]
\caption{SAMO-GIT-BO (one patient, one seed)}
\label{alg:samo}
\begin{algorithmic}[1]
\Require $n_0 = 20$, $I = 100$, $r = 10$, $m = 5000$, $\beta = 2.33$, $\delta = 0.5$, scale $s$
\State $\mathcal{D} \gets$ safe anchor $+$ 19 Latin-hypercube points~\cite{mckay1979lhs}, simulated
\For{$i = 1, \dots, I$}
  \State $\mathbf{w} \sim$ uniform on the simplex; $g_{\mathbf{w}}$ from Eq.~(\ref{eq:cheb})
  \State condition TabPFN regressors and classifier on $\mathcal{D}$
  \State $\mathbf{V}_r \gets$ top-$r$ eigenvectors of $\mathbf{H}$, Eq.~(\ref{eq:subspace})
  \State $X \gets m$ candidates from Eq.~(\ref{eq:cand})
  \State $S \gets \{\mathbf{x} \in X : \pfeas(\mathbf{x}) \ge \delta\}$ \Comment{hard filter}
  \State $\mathbf{x}_i \gets \arg\max_{S}\alpha$, Eq.~(\ref{eq:acq}); fallback if $S = \emptyset$
  \State $\mathcal{D} \gets \mathcal{D} \cup \{(\mathbf{x}_i, f_1, f_2, c)\}$ from one simulation
\EndFor
\State \Return non-dominated safe points of $\mathcal{D}$
\end{algorithmic}
\end{algorithm}

\subsection{Experimental Setup}
\label{sec:setup}
\textbf{Experiments.} The main experiment (E2) optimises insulin protocols in simglucose; a smaller
synthetic experiment (E1, Section~\ref{sec:e1}) tests the methods on a standard benchmark function.

\textbf{Scenario.} E2 uses three adult virtual patients of simglucose (pinned to one commit) with its
continuous glucose monitor (CGM) and insulin-pump models.
A basal--bolus controller delivers the protocol's hourly basal rate and, at each announced meal, a bolus of
$\text{carbs}/\mathrm{CR} + \mathbb{1}[g > 150](g - 140)/\mathrm{CF}$ with the block's carbohydrate ratio CR
and correction factor CF; at default settings it reproduces simglucose's reference controller exactly. Each evaluation
simulates three days of three meals (50, 70, 80~g, sizes $\times\,\mathcal{U}(0.8, 1.2)$, times $\pm 30$~min);
lunch is bolused on only one day, a common adherence failure~\cite{burdick2004}. Simpler scenarios failed:
with all meals announced the default was near the TIR ceiling, and with one repeated day the optimisers
learned to pre-dose the missed lunch. Seeds 0--4 are used for optimisation, 100--104 are held out.

\textbf{Initial design, anchor and fallback.} Every run starts from the same 20 points: a known-safe
\emph{anchor} protocol and 19 points from a seeded Latin hypercube design~\cite{mckay1979lhs}, which spreads
points evenly over the box. The default protocol is not reliably safe (TBR 0.050 for \texttt{adult\#001},
seed~2), but with every correction factor at $1.5\times$, which makes correction boluses two-thirds as large,
it had TBR 0 on all 30 patient--seed pairs at the default's TIR. Every method, baselines included, evaluates
this protocol first, so no method gets a known-good point the others lack. Metrics are computed on the true
glucose trace, while the controller acts on noisy CGM values.

\textbf{Baselines and ablations.} Sobol (random search); qNEHVI~\cite{daulton2021qnehvi} and
qParEGO~\cite{knowles2006parego} in BoTorch~\cite{balandat2020botorch} with GPs for TIR, CV and TBR and the
constraint $c \le \tau$~\cite{ament2023logei}; and GIT-BO-scalarized, which ignores the constraint. Ablations:
AB1 (GPs instead of TabPFN), AB2 (filter off), V1 (per-objective subspaces). GIT-BO-family methods run at
$s = 0.2$ and $s = 1$. Table~\ref{tab:setup} summarises the setup.

\textbf{Software and compute.} The method uses TabPFN 9.0.0 with the v2 weights~\cite{hollmann2025tabpfn},
BoTorch 0.18.1~\cite{balandat2020botorch} and PyTorch 2.14~\cite{paszke2019}; the classifier baselines use
scikit-learn~\cite{pedregosa2011}. A three-day simulation takes 10--20~s on one CPU core and dominates each
evaluation; the experiments total 35,760 evaluations and 123.5~hours of compute, run in parallel.

\begin{table}[!t]
\caption{Experimental Setup of the Main Experiment}
\label{tab:setup}
\centering
\footnotesize
\begin{tabular}{@{}L{25mm}L{58mm}@{}}
\toprule
Item & Setting\\
\midrule
Simulator & simglucose @ \texttt{a6f6777} (UVA/Padova 2008)~\cite{xie2018simglucose,dallaman2014}\\
Patients $\times$ seeds & \texttt{adult\#001--\#003} $\times$ seeds 0--4 $=$ 15 runs per method\\
Decision vector & $D = 32$ (24 basal, 4 CR, 4 CF), each $0.5$--$1.5\times$ default\\
Budget & 20 shared initial points $+$ 100 iterations ($q = 1$)\\
Methods & 4 baselines; SAMO-GIT-BO and 3 ablations at $s \in \{0.2, 1\}$ (13 methods, 189 runs)\\
GIT-BO settings & $r = 10$, $m = 5{,}000$, $\beta = 2.33$, deterministic UCB\\
Safety & TabPFN classifier, $\delta = 0.5$, safe fallback\\
Held-out check & best protocol per run, re-simulated on seeds 100--104\\
\bottomrule
\end{tabular}
\end{table}

\section{Evaluation and Results}
\label{sec:results}

\subsection{Main Comparison}
\begin{figure*}[!t]
\centering
\includegraphics[width=\textwidth]{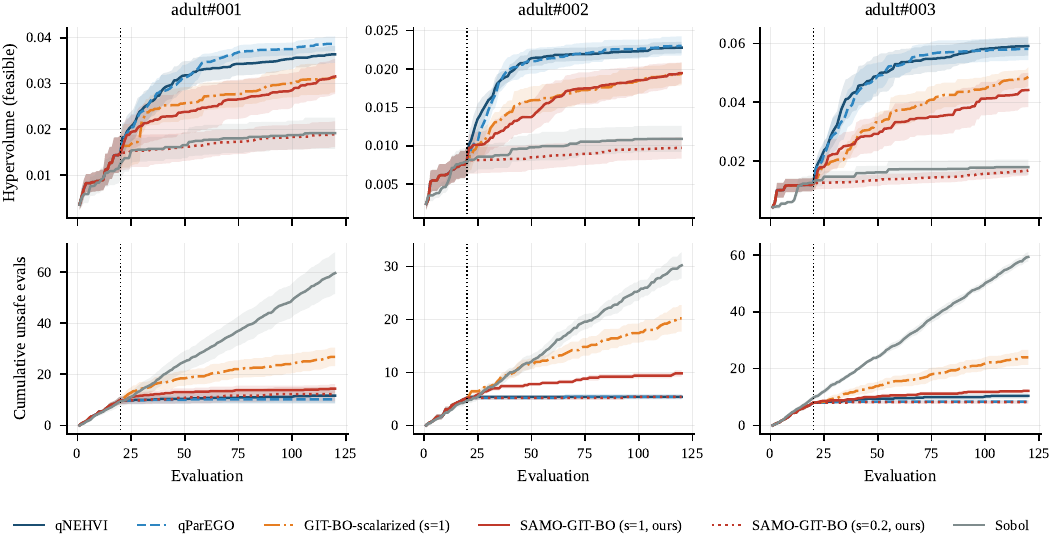}
\caption{Search progress per patient. Top: hypervolume of the safe points found so far; bottom: cumulative
unsafe evaluations. Mean over 5 seeds $\pm 1$ s.e.; dotted line: end of the 20-point initial design.}
\label{fig:curves}
\end{figure*}

\begin{figure}[!t]
\centering
\includegraphics[width=\columnwidth]{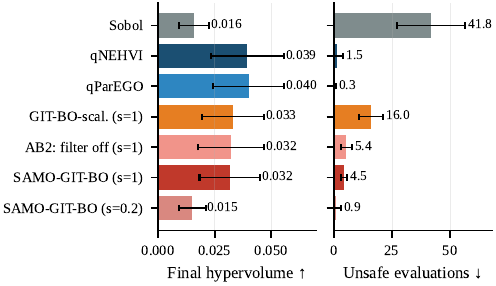}
\caption{Comparison with state-of-the-art methods: final hypervolume and unsafe evaluations per run,
mean $\pm$ std over 15 runs.}
\label{fig:bars}
\end{figure}

Table~\ref{tab:bo} and Figs.~\ref{fig:curves}--\ref{fig:bars} give the main result. Random search shows that
the constraint binds: Sobol makes $41.8 \pm 14.6$ unsafe evaluations per run. At the code's step size $s = 0.2$,
every GIT-BO variant stays close to its starting point: it is nearly safe ($0.9$ unsafe evaluations for
SAMO-GIT-BO) but reaches only the hypervolume of random search ($0.0151$ vs.\ $0.0160$). At the paper's step
size $s = 1$ the hypervolume of every GIT-BO variant roughly doubles. There, the constraint-blind
GIT-BO-scalarized makes $16.0 \pm 5.1$ unsafe evaluations per run and SAMO-GIT-BO $4.5 \pm 1.4$, 3.6 times
fewer, at the same hypervolume. The GP baselines qNEHVI and qParEGO reach about 25\% more hypervolume
($0.0394$ and $0.0399$) with fewer unsafe evaluations ($1.5$ and $0.3$). The large standard deviations of the
pooled hypervolume mostly reflect differences between patients (Fig.~\ref{fig:curves}); the per-patient columns of Table~\ref{tab:bo} are much tighter. The ablations at
$s = 0.2$ are within $0.0011$ HV and $0.5$ unsafe evaluations of SAMO-GIT-BO.

\begin{table*}[!t]
\caption{Final Hypervolume (Safe Points) and Unsafe Evaluations per Run (of 100), Mean $\pm$ Std over Runs
(3 Patients $\times$ 5 Seeds). Higher HV Is Better; Fewer Unsafe Evaluations Are Better}
\label{tab:bo}
\centering
\footnotesize
\begin{tabular}{@{}llcccccc@{}}
\toprule
Method & $s$ & Runs & Final HV (all) & Unsafe evals (all) & HV \texttt{adult\#001} & HV \texttt{adult\#002} & HV \texttt{adult\#003}\\
\midrule
Sobol (random) & -- & 15 & $0.0160 \pm 0.0066$ & $41.8 \pm 14.6$ & $0.0191 \pm 0.0076$ & $0.0109 \pm 0.0038$ & $0.0179 \pm 0.0057$\\
qNEHVI~\cite{daulton2021qnehvi} & -- & 15 & $0.0394 \pm 0.0162$ & $1.5 \pm 2.5$ & $0.0364 \pm 0.0042$ & $0.0228 \pm 0.0017$ & $\mathbf{0.0591 \pm 0.0073}$\\
qParEGO~\cite{knowles2006parego} & -- & 15 & $\mathbf{0.0399 \pm 0.0158}$ & $\mathbf{0.3 \pm 0.5}$ & $\mathbf{0.0387 \pm 0.0036}$ & $\mathbf{0.0230 \pm 0.0028}$ & $0.0582 \pm 0.0086$\\
\midrule
GIT-BO-scalarized~\cite{yu2026gitbo} & 0.2 & 15 & $0.0147 \pm 0.0058$ & $2.9 \pm 4.1$ & $0.0187 \pm 0.0063$ & $0.0094 \pm 0.0033$ & $0.0158 \pm 0.0033$\\
\rowcolor{safe} SAMO-GIT-BO (ours) & 0.2 & 15 & $0.0151 \pm 0.0058$ & $0.9 \pm 2.0$ & $0.0189 \pm 0.0062$ & $0.0097 \pm 0.0031$ & $0.0168 \pm 0.0035$\\
\quad AB2: filter off & 0.2 & 15 & $0.0152 \pm 0.0058$ & $0.9 \pm 2.1$ & $0.0191 \pm 0.0061$ & $0.0097 \pm 0.0032$ & $0.0168 \pm 0.0034$\\
\quad AB1: GP surrogate & 0.2 & 15 & $0.0162 \pm 0.0062$ & $0.4 \pm 1.1$ & $0.0199 \pm 0.0066$ & $0.0102 \pm 0.0032$ & $0.0184 \pm 0.0034$\\
\quad V1: per-objective subspace & 0.2 & 15 & $0.0153 \pm 0.0062$ & $0.9 \pm 1.1$ & $0.0189 \pm 0.0065$ & $0.0097 \pm 0.0031$ & $0.0173 \pm 0.0048$\\
\midrule
GIT-BO-scalarized~\cite{yu2026gitbo} & 1 & 15 & $0.0331 \pm 0.0137$ & $16.0 \pm 5.1$ & $0.0313 \pm 0.0072$ & $0.0194 \pm 0.0033$ & $0.0486 \pm 0.0071$\\
\rowcolor{safe} SAMO-GIT-BO (ours) & 1 & 15 & $0.0317 \pm 0.0134$ & $4.5 \pm 1.4$ & $0.0315 \pm 0.0086$ & $0.0195 \pm 0.0031$ & $0.0441 \pm 0.0130$\\
\quad AB2: filter off & 1 & 15 & $0.0323 \pm 0.0146$ & $5.4 \pm 2.3$ & $0.0302 \pm 0.0097$ & $0.0195 \pm 0.0026$ & $0.0471 \pm 0.0128$\\
\quad AB1: GP surrogate$^\dagger$ & 1 & 9 & $0.0321 \pm 0.0129$ & $3.1 \pm 2.4$ & $0.0348 \pm 0.0079$ & $0.0214 \pm 0.0028$ & $0.0493 \pm 0.0103$\\
\quad V1: per-objective subspace & 1 & 15 & $0.0329 \pm 0.0152$ & $4.7 \pm 2.4$ & $0.0308 \pm 0.0079$ & $0.0195 \pm 0.0030$ & $0.0485 \pm 0.0144$\\
\bottomrule
\multicolumn{8}{@{}l}{\scriptsize $^\dagger$9 of 15 runs (3, 4 and 2 per patient): six runs were not available at analysis time (incomplete copies from Colab).}
\end{tabular}
\end{table*}

\textbf{Statistical tests} (Table~\ref{tab:stats}). The reduction in unsafe evaluations against
GIT-BO-scalarized is significant while the hypervolume difference is not; the filter (b) and the
per-objective subspace (c) make no significant difference; both GP baselines beat SAMO-GIT-BO on both metrics.
The one result in favour of the GP surrogate (f) rests on 9 of 15 runs and is provisional.

\begin{table}[!t]
\caption{Paired Exact Wilcoxon Tests, Holm-Corrected over 14 Tests: Median Difference ($p_{\text{Holm}}$).
Suffix s1: Candidate Scale $s = 1$; SAMO: SAMO-GIT-BO; GIT-BO-scal.: GIT-BO-scalarized}
\label{tab:stats}
\centering
\footnotesize
\setlength{\tabcolsep}{3pt}
\begin{tabular}{@{}lcc@{}}
\toprule
Comparison (first $-$ second) & HV & Unsafe\\
\midrule
(a) SAMO-s1 $-$ GIT-BO-scal.-s1 & $-0.0002$ (1.000) & $-11.0$ (\textbf{0.001})\\
(b) SAMO-s1 $-$ AB2-s1 (filter off) & $-0.0007$ (1.000) & $-1.0$ (0.522)\\
(c) SAMO-s1 $-$ V1-s1 & $0.0000$ (1.000) & $0.0$ (1.000)\\
(d) SAMO-s1 $-$ SAMO ($s$=0.2) & $0.0112$ (\textbf{0.001}) & $4.0$ (\textbf{0.002})\\
(e1) SAMO-s1 $-$ qNEHVI & $-0.0056$ (\textbf{0.002}) & $3.0$ (\textbf{0.011})\\
(e2) SAMO-s1 $-$ qParEGO & $-0.0082$ (\textbf{0.001}) & $5.0$ (\textbf{0.001})\\
(f) AB1-s1 $-$ SAMO-s1 ($n = 9$) & $0.0029$ (\textbf{0.027}) & $-2.0$ (1.000)\\
\bottomrule
\end{tabular}
\end{table}

\subsection{The Safety Layer and Robustness}
At $s = 1$ the filter refuses 32.9\% of the 5,000 candidates per iteration on average (25--42\% per patient)
and the fallback is never needed, yet
turning it off (AB2) only raises unsafe evaluations from 4.5 to 5.4: most of the gain comes from the
$\pfeas$ weighting. The two subspace constructions agree because two eigenvalues, one per objective, carry
on average 85\% ($s = 1$) and 92\% ($s = 0.2$) of $\mathbf{H}$. The constraint's main gradient direction (the top eigenvector of the TBR model's
gradient matrix) also lies almost entirely inside the objective subspace: 99\% of its squared length falls in
the span of $\mathbf{V}_r$, so a separate constraint subspace would add little at this dimension. At
$s = 0.2$ the filter refuses only 2.3\% of candidates, and the fallback was used once in 1,500 iterations. The TabPFN classifier beats a constant base-rate predictor on the points it chose
(Brier~\cite{brier1950} 0.038 vs.\ 0.043; expected calibration error 0.013) but is overconfident: protocols that
turned out unsafe received a mean $\pfeas$ of 0.88, and never less than 0.52; the GP classifier of AB1 does not beat the constant (0.030 vs.\
0.030) and gave every unsafe point it chose $\pfeas \ge 0.89$.

\textbf{Held-out scenarios.} Each run's best safe protocol was re-simulated on seeds 100--104, which change
meals, the missed-bolus day and sensor noise (Table~\ref{tab:robust}). The best protocols of qNEHVI, qParEGO
and Sobol break the constraint in 10 of 75 evaluations each, those of SAMO-GIT-BO in 4 ($s = 0.2$) and 6
($s = 1$). The GP baselines keep the highest held-out TIR but also lose the most between optimisation and
held-out seeds (0.990 to 0.960 for qNEHVI). The default and fallback protocols never break the constraint.

\begin{table}[!t]
\caption{Best Protocol per Run Re-Simulated on Held-Out Seeds: TIR (Optimisation $\to$ Held-Out) and
Evaluations with TBR $> 0.04$}
\label{tab:robust}
\centering
\footnotesize
\setlength{\tabcolsep}{3.5pt}
\begin{tabular}{@{}lccc@{}}
\toprule
Method & TIR in-sample & TIR held-out & Unsafe / evals\\
\midrule
Default protocol & -- & $0.841 \pm 0.061$ & 0 / 15\\
Safe fallback & -- & $0.839 \pm 0.062$ & 0 / 15\\
Sobol & $0.921$ & $0.903 \pm 0.068$ & 10 / 75\\
qNEHVI & $0.990$ & $\mathbf{0.960 \pm 0.034}$ & 10 / 75\\
qParEGO & $0.985$ & $0.958 \pm 0.028$ & 10 / 75\\
GIT-BO-scalarized ($s$=0.2) & $0.921$ & $0.901 \pm 0.066$ & 5 / 75\\
SAMO-GIT-BO ($s$=0.2) & $0.921$ & $0.899 \pm 0.069$ & \textbf{4 / 75}\\
GIT-BO-scalarized ($s$=1) & $0.971$ & $0.942 \pm 0.045$ & 8 / 75\\
SAMO-GIT-BO ($s$=1) & $0.964$ & $0.946 \pm 0.046$ & 6 / 75\\
AB2 filter off ($s$=1) & $0.967$ & $0.949 \pm 0.043$ & 7 / 75\\
\bottomrule
\end{tabular}
\end{table}

\subsection{Evaluation of the Safety Classifier}
\label{sec:clf}
\textbf{Dataset and class balance.} The classification dataset contains every unique (patient, protocol)
pair evaluated by any method in E2: 19,471 protocols from 15 patient--seed groups, of which 7.5\% are unsafe
(9.4\%, 5.3\% and 7.9\% for \texttt{adult\#001}, \texttt{\#002} and \texttt{\#003}). The label is a
deterministic function of (patient, $\mathbf{x}$); we found no conflicting labels.

\textbf{Models.} Logistic regression and $k$NN ($k = 15$, distance-weighted) use standardised inputs;
logistic regression and the random forest (300 trees) use class-balanced weights; the MLP has hidden layers of
64 and 32 units, Adam and early stopping; the GP classifier has a radial basis function kernel with one length scale per input (automatic relevance
determination). Exact GP classification
costs $O(n^3)$ and TabPFN's cost grows with its context, so both are trained on a random subsample of 1,000
points. TabPFN uses the same checkpoint as our method.

\textbf{Held-out patients} (Table~\ref{tab:lopo}). TabPFN reaches ROC--AUC $0.941 \pm 0.036$, level with the
MLP and random forest and ahead of the GP classifier, with the best PR--AUC (0.730) and precision. The 5-fold CV on the development patients
(LOPO-CV) gives similar ROC--AUC values: random forest 0.952, MLP 0.941, TabPFN 0.939, GP classifier 0.925.

\begin{figure}[!t]
\centering
\begin{minipage}[c]{0.55\columnwidth}\centering
\includegraphics[width=\linewidth]{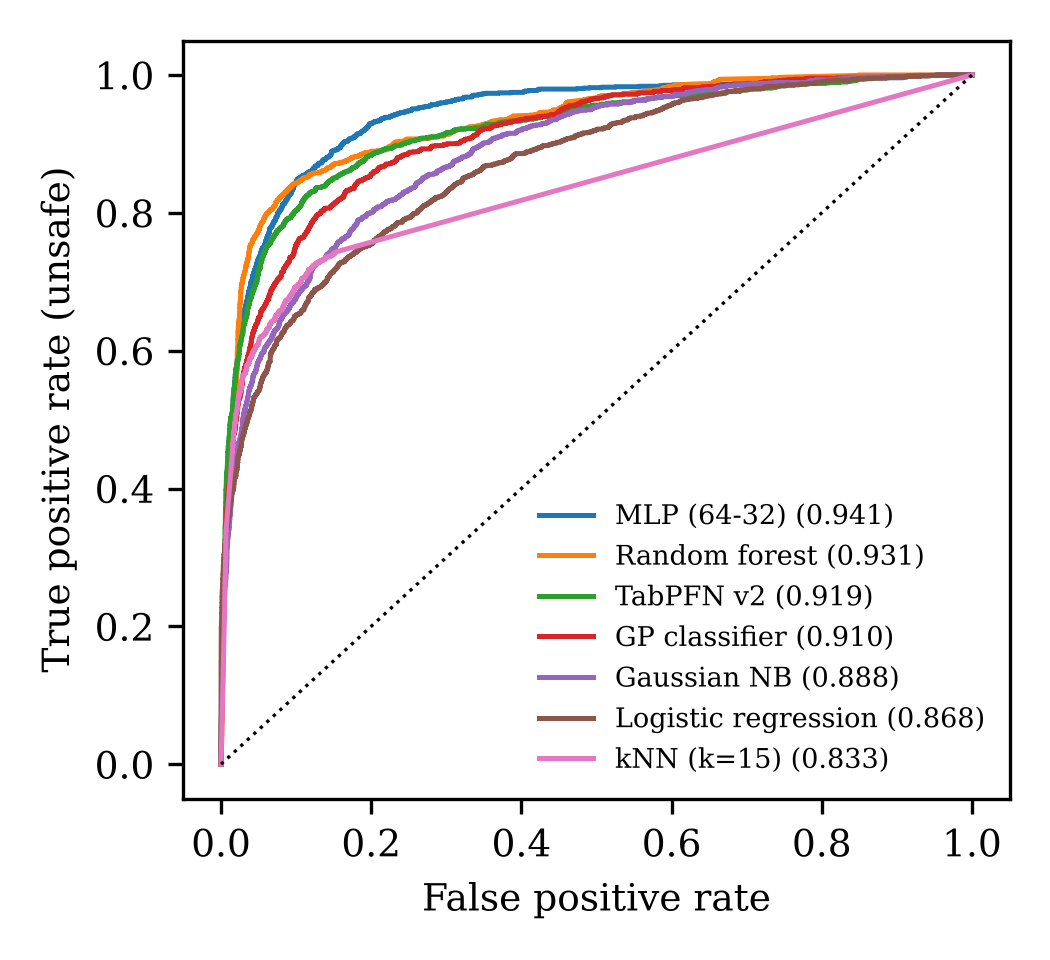}
\end{minipage}\hfill
\begin{minipage}[c]{0.43\columnwidth}\centering
\includegraphics[width=\linewidth]{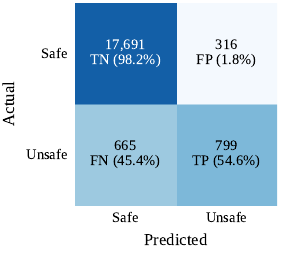}
\end{minipage}
\caption{Left: ROC curves pooled over the three held-out patients (AUC in brackets). Right: confusion matrix
of TabPFN at threshold 0.5, pooled over the three held-out patients ($n = 19{,}471$; percentages per actual class).}
\label{fig:roccm}
\end{figure}

\textbf{Train--test split and 5-fold CV} (Table~\ref{tab:cv}). When every patient appears in training, all
scores rise. On the 80/20 split TabPFN has the best accuracy (0.965), $F_1$ (0.679), ROC--AUC (0.981) and
PR--AUC (0.764); the MLP has the best balanced accuracy (0.832). Under 5-fold CV the random forest leads on ROC--AUC ($0.964 \pm 0.021$)
and TabPFN is third ($0.942 \pm 0.043$), with a larger spread across folds. kNN shows why accuracy alone
is not enough: on the 80/20 split it reaches 94.3\% accuracy by predicting almost every protocol as safe
(recall 0.004; its precision of 1.000 rests on a single correct unsafe prediction), and on held-out
patients it scores 0.945 accuracy but finds only 46\% of unsafe protocols. Pooled over the three held-out
patients, TabPFN wrongly rejects 1.8\% of safe protocols but lets 45\% of unsafe ones pass at 0.5
(Fig.~\ref{fig:roccm}).

\begin{table*}[!t]
\caption{Unsafe-Protocol Detection on a Held-Out Patient, Mean $\pm$ Std over the Three Held-Out Patients
(Positive Class = Unsafe; Threshold 0.5)}
\label{tab:lopo}
\centering
\footnotesize
\begin{tabular}{@{}lccccccc@{}}
\toprule
Model & ROC--AUC & PR--AUC & Balanced acc. & Recall (unsafe) & Precision & $F_1$ & Accuracy\\
\midrule
MLP (64-32) & $\mathbf{0.943 \pm 0.030}$ & $0.694 \pm 0.021$ & $\mathbf{0.821 \pm 0.069}$ & $0.672 \pm 0.145$ & $0.646 \pm 0.083$ & $\mathbf{0.646 \pm 0.018}$ & $0.946 \pm 0.009$\\
\rowcolor{safe} TabPFN v2 (ours) & $0.941 \pm 0.036$ & $\mathbf{0.730 \pm 0.063}$ & $0.779 \pm 0.078$ & $0.576 \pm 0.174$ & $\mathbf{0.762 \pm 0.206}$ & $0.622 \pm 0.035$ & $\mathbf{0.950 \pm 0.009}$\\
Random forest & $0.936 \pm 0.032$ & $0.691 \pm 0.111$ & $0.784 \pm 0.038$ & $0.590 \pm 0.089$ & $0.709 \pm 0.195$ & $0.625 \pm 0.060$ & $0.948 \pm 0.007$\\
GP classifier & $0.915 \pm 0.041$ & $0.623 \pm 0.088$ & $0.761 \pm 0.047$ & $0.547 \pm 0.101$ & $0.656 \pm 0.153$ & $0.582 \pm 0.041$ & $0.942 \pm 0.015$\\
Gaussian naive Bayes & $0.889 \pm 0.018$ & $0.580 \pm 0.093$ & $0.791 \pm 0.033$ & $0.682 \pm 0.040$ & $0.364 \pm 0.120$ & $0.468 \pm 0.109$ & $0.883 \pm 0.031$\\
Logistic regression & $0.871 \pm 0.041$ & $0.581 \pm 0.061$ & $0.777 \pm 0.039$ & $\mathbf{0.797 \pm 0.055}$ & $0.211 \pm 0.039$ & $0.331 \pm 0.045$ & $0.760 \pm 0.050$\\
kNN ($k = 15$) & $0.839 \pm 0.023$ & $0.542 \pm 0.116$ & $0.723 \pm 0.027$ & $0.461 \pm 0.060$ & $0.724 \pm 0.189$ & $0.551 \pm 0.057$ & $0.945 \pm 0.008$\\
\bottomrule
\end{tabular}
\end{table*}

\begin{table*}[!t]
\caption{Unsafe-Protocol Detection with an 80/20 Train--Test Split and with 5-Fold Cross-Validation, Both Grouped
by Run (Features: 32 Settings $+$ Patient). Positive Class = Unsafe; Threshold 0.5}
\label{tab:cv}
\centering
\footnotesize
\begin{tabular}{@{}lccccccc@{}}
\toprule
Model & Accuracy & Precision & Recall (unsafe) & $F_1$ & ROC--AUC & PR--AUC & Balanced acc.\\
\midrule
\multicolumn{8}{@{}l}{\textit{80/20 train--test split (12 training runs, 15,457 protocols; 3 test runs, 4,014 protocols)}}\\
Random forest & $0.954$ & $0.620$ & $0.500$ & $0.553$ & $0.971$ & $0.660$ & $0.741$\\
MLP (64-32) & $0.955$ & $0.587$ & $0.693$ & $0.636$ & $0.944$ & $0.671$ & $\mathbf{0.832}$\\
\rowcolor{safe} TabPFN v2 (ours) & $\mathbf{0.965}$ & $0.717$ & $0.645$ & $\mathbf{0.679}$ & $\mathbf{0.981}$ & $\mathbf{0.764}$ & $0.815$\\
GP classifier & $0.953$ & $0.571$ & $0.689$ & $0.624$ & $0.957$ & $0.623$ & $0.829$\\
Gaussian naive Bayes & $0.878$ & $0.277$ & $0.715$ & $0.400$ & $0.891$ & $0.547$ & $0.801$\\
Logistic regression & $0.814$ & $0.203$ & $\mathbf{0.781}$ & $0.322$ & $0.892$ & $0.603$ & $0.798$\\
kNN ($k = 15$) & $0.943$ & $\mathbf{1.000}$ & $0.004$ & $0.009$ & $0.814$ & $0.435$ & $0.502$\\
\midrule
\multicolumn{8}{@{}l}{\textit{5-fold cross-validation grouped by run, mean $\pm$ std over the 5 folds}}\\
Random forest & $\mathbf{0.953 \pm 0.013}$ & $\mathbf{0.803 \pm 0.079}$ & $0.521 \pm 0.114$ & $0.621 \pm 0.057$ & $\mathbf{0.964 \pm 0.021}$ & $\mathbf{0.781 \pm 0.038}$ & $0.755 \pm 0.054$\\
MLP (64-32) & $0.940 \pm 0.031$ & $0.652 \pm 0.171$ & $0.660 \pm 0.078$ & $\mathbf{0.636 \pm 0.089}$ & $0.951 \pm 0.018$ & $0.749 \pm 0.049$ & $\mathbf{0.812 \pm 0.026}$\\
\rowcolor{safe} TabPFN v2 (ours) & $0.927 \pm 0.066$ & $0.713 \pm 0.275$ & $0.592 \pm 0.127$ & $0.597 \pm 0.157$ & $0.942 \pm 0.043$ & $0.722 \pm 0.138$ & $0.774 \pm 0.048$\\
GP classifier & $0.924 \pm 0.070$ & $0.660 \pm 0.256$ & $0.630 \pm 0.104$ & $0.604 \pm 0.165$ & $0.938 \pm 0.046$ & $0.697 \pm 0.158$ & $0.790 \pm 0.048$\\
Gaussian naive Bayes & $0.903 \pm 0.021$ & $0.422 \pm 0.087$ & $0.690 \pm 0.076$ & $0.515 \pm 0.043$ & $0.903 \pm 0.014$ & $0.623 \pm 0.027$ & $0.806 \pm 0.032$\\
Logistic regression & $0.783 \pm 0.062$ & $0.241 \pm 0.083$ & $\mathbf{0.791 \pm 0.073}$ & $0.360 \pm 0.081$ & $0.885 \pm 0.019$ & $0.616 \pm 0.066$ & $0.787 \pm 0.020$\\
kNN ($k = 15$) & $0.925 \pm 0.017$ & $0.486 \pm 0.501$ & $0.004 \pm 0.005$ & $0.007 \pm 0.009$ & $0.798 \pm 0.048$ & $0.420 \pm 0.155$ & $0.502 \pm 0.002$\\
\bottomrule
\end{tabular}
\end{table*}

\begin{figure}[!t]
\centering
\includegraphics[width=0.62\columnwidth]{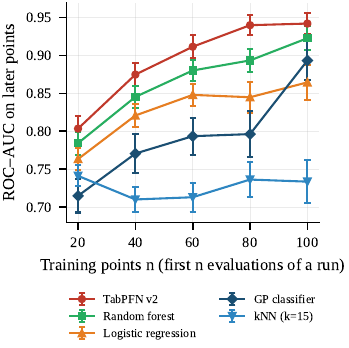}
\caption{ROC--AUC when training on the first $n$ evaluations of a run and testing on its later ones;
mean $\pm$ s.e.\ over E2 runs.}
\label{fig:auc_n}
\end{figure}

\textbf{Small data.} Inside BO the classifier sees only 20--120 points of one run. There,
TabPFN is the best model at every size, rising from ROC--AUC 0.80 at $n = 20$ to 0.94 at $n = 100$
(Fig.~\ref{fig:auc_n}), against 0.72--0.89 for the GP classifier and 0.78--0.92 for the random forest: its
advantage is largest exactly where the method uses it. The probabilities logged during the runs agree, with
an online ROC--AUC of 0.80--0.89.

\subsection{Synthetic Benchmark and Reproduction Check}
\label{sec:e1}
On C2DTLZ2~\cite{deb2005dtlz} the optimum sits at the centre of the box, where the centroid of a
space-filling design also lies, so a centroid-based search starts at the optimum. We therefore shifted it by
0.70 ($D = 30$) and 1.42 ($D = 100$). There (Table~\ref{tab:e1}) qNEHVI reaches HV 0.224 at $D = 30$ while
every GIT-BO variant stays near the anchor's 0.0625, and at $D = 100$ no method improves on it; SAMO-GIT-BO
stays safe only because its filter refuses almost every candidate and it falls back in 468--483 of 500
iterations.

\begin{table}[!t]
\caption{Shifted C2DTLZ2: Final HV and Infeasible Evaluations after the Initial Design (of 100)}
\label{tab:e1}
\centering
\footnotesize
\setlength{\tabcolsep}{3.5pt}
\begin{tabular}{@{}lcccc@{}}
\toprule
& \multicolumn{2}{c}{HV} & \multicolumn{2}{c}{Infeasible}\\
Method & $D = 30$ & $D = 100$ & $D = 30$ & $D = 100$\\
\midrule
Sobol & 0.0625 & 0.0625 & 100 & 100\\
qNEHVI & \textbf{0.2243} & 0.0625 & 67.2 & 100\\
qParEGO$^\ast$ & 0.1375 & 0.0634 & 89.8 & 99.8\\
GIT-BO-scalarized ($s$=0.2) & 0.0678 & 0.0625 & 99.0 & 100\\
SAMO-GIT-BO ($s$=0.2) & 0.0656 & 0.0646 & 5.6 & 5.2\\
SAMO-GIT-BO ($s$=1) & 0.0625 & 0.0625 & \textbf{3.4} & \textbf{4.0}\\
\bottomrule
\multicolumn{5}{@{}l}{\scriptsize $^\ast$4 of 5 seeds at $D = 30$.}
\end{tabular}
\end{table}

We also compared our GIT-BO implementation with the authors' code on the Ackley test function ($D = 100$).
With 5 seeds for ours and 4 for the original, the two agree at 50 and 100 iterations, the length of our
runs, but ours is better at 200 ($8.95 \pm 0.12$ vs.\ $9.35 \pm 0.08$), so the consistency criterion we
fixed in advance is not met. The likely causes are two documented deviations: deterministic UCB and
gradients at the observations.

\section{Discussion}
\label{sec:discussion}
\textbf{What the safety classifier buys.} The main positive result is a safety result. With the same
surrogate, scalarisation and candidate generator, adding a learned feasibility weight cuts unsafe evaluations
3.6-fold without costing hypervolume. One caveat applies: GIT-BO-scalarized also builds its subspace from a
different gradient (that of the scalarised objective), so this comparison changes more than the safety
weighting alone. The ablations locate the effect in the probability weighting (A2), not in the hard filter
(A3): the filter removed a third of the candidates, yet turning it off changed the number of unsafe
evaluations by less than the run-to-run noise.

\textbf{Comparison with the state of the art.} At $D = 32$ the GP methods remain better on both axes.
This is consistent with the GIT-BO paper, whose advantage over GPs grows with dimension; 32 is below the regime
it targets, so the comparison is not a verdict on foundation-model BO in high dimension. The step size explains much of the gap: GIT-BO samples around the centroid of the observations, so at
$s = 0.2$ its best protocols stay near the default (distance 0.93) while those of the GP baselines lie at 2.5,
with 68--69\% of settings at a bound. This locality acts as an implicit trust region around the current
therapy and makes the GIT-BO family more robust on held-out scenarios (Table~\ref{tab:robust}); since the
constraint-blind GIT-BO-scalarized is about as robust, we credit this to locality, not to the safety layer.
With $s = 1$ the protocols move further out (distance 1.6--1.8) and the hypervolume doubles, but the gap to
the GP methods remains.

\textbf{Reading the classifier results.} Unsafe protocols are predictable (ROC--AUC 0.94 on unseen patients),
but at 0.5 the best models catch only 55--67\% of them and the probabilities are overconfident, so a
classifier can reduce unsafe trials but not rule them out. TabPFN's advantage is specific to small data: with thousands of points the random forest and the MLP catch up.

\textbf{Biased sample.} The labelled protocols are those the optimisers chose, a \emph{biased sample} concentrated near the default and
each method's favoured regions, so the results describe that population, which is the one that matters
inside BO, and should not be read as accuracy over the whole 32-dimensional search space.

\textbf{Simulation only.} All results come from the UVA/Padova simulator, not from patients. The virtual
patients have fixed physiology with no exercise, illness, stress or day-to-day change in insulin
sensitivity, our scenario models only one adherence failure, and three adults are not a population. Any
clinical use would need a stricter, calibrated safety threshold and validation on real data.

\textbf{Limitations.}
\begin{itemize}
\item Three virtual patients and five seeds: differences of about one unsafe evaluation per run between
variants are within noise, and the patient-level classifier estimates rest on $n = 3$.
\item Safety is empirical: neither A2 nor A3 gives a probabilistic guarantee, unlike SafeOpt.
\item The $s = 1$ runs and the shifted benchmark were added after first results were known. Both were
written down before any run under them, and neither improved the method's standing, but they are post hoc.
\item At $s = 0.2$, in 4--5 of 15 runs per GIT-BO variant the best protocol was a shared initial point.
\item The AB1 ($s = 1$) ablation has 9 of 15 runs, so test (f) is provisional.
\item The budget is 120 evaluations with one proposal per iteration; batch proposals were not tested.
\end{itemize}

\section{Conclusion and Future Work}
\label{sec:conclusion}
We extended GIT-BO, a high-dimensional Bayesian optimiser built on the tabular foundation model TabPFN,
to two objectives and a safety constraint, and tested it on 32-dimensional insulin-pump protocol optimisation
in a type~1 diabetes simulator. A TabPFN safety classifier that weights the acquisition by the probability of
safety cuts unsafe trials 3.6-fold relative to unconstrained GIT-BO at unchanged hypervolume. Evaluated as a
classifier, the same model detects unsafe protocols on an unseen patient with ROC--AUC 0.94 and is the best of
five classifiers in the small-data regime of BO. At this dimension, however, the constrained GP baselines
qNEHVI and qParEGO remain stronger in both hypervolume and safety, so the benefit of our additions is safety
relative to GIT-BO, not better optimisation than the state of the art.

Future work follows from the limitations: (i)~calibrating the classifier, for example with temperature
scaling~\cite{guo2017calibration}, so that the filter can target a chosen unsafe-recall level; (ii)~higher
dimensions, such as 15-minute basal schedules ($D \ge 100$), where GP methods are expected to struggle;
(iii)~more patients, including adolescents and children, with a check of simulated glucose traces against real
CGM data such as OhioT1DM~\cite{marling2020ohio}; and (iv)~batch proposals that evaluate several protocols per
iteration in parallel.

\section*{Code Availability}
The code, experiment configurations and result files are available at
\url{https://github.com/Pilaviks/samo-gitbo}.

\section*{Generative AI Statement}
The authors used Claude (Anthropic) to help write and debug code, edit the text of this paper, and prepare figures and tables from the saved results. All experiments were designed and run by
the authors. Every number comes from the authors' code and was checked against the saved results. The
authors reviewed all content and take full responsibility for it.

\bibliographystyle{IEEEtran}
\bibliography{refs}

@inproceedings{yu2026gitbo,
  author    = {Yu, Rosen Ting-Ying and Picard, Cyril and Ahmed, Faez},
  title     = {{GIT-BO}: High-dimensional {B}ayesian optimization with tabular foundation models},
  booktitle = {Proc. Int. Conf. Learn. Represent. (ICLR)},
  year      = {2026},
  note      = {arXiv:2505.20685}
}

@article{hollmann2025tabpfn,
  author  = {Hollmann, Noah and M{\"u}ller, Samuel and Purucker, Lennart and Krishnakumar, Arjun and K{\"o}rfer, Max and Hoo, Shi Bin and Schirrmeister, Robin Tibor and Hutter, Frank},
  title   = {Accurate predictions on small data with a tabular foundation model},
  journal = {Nature},
  volume  = {637},
  pages   = {319--326},
  year    = {2025},
  doi     = {10.1038/s41586-024-08328-6}
}

@inproceedings{hollmann2023tabpfn,
  author    = {Hollmann, Noah and M{\"u}ller, Samuel and Eggensperger, Katharina and Hutter, Frank},
  title     = {{TabPFN}: A transformer that solves small tabular classification problems in a second},
  booktitle = {Proc. Int. Conf. Learn. Represent. (ICLR)},
  year      = {2023}
}

@inproceedings{muller2022pfn,
  author    = {M{\"u}ller, Samuel and Hollmann, Noah and Pineda Arango, Sebastian and Grabocka, Josif and Hutter, Frank},
  title     = {Transformers can do {B}ayesian inference},
  booktitle = {Proc. Int. Conf. Learn. Represent. (ICLR)},
  year      = {2022}
}

@article{shahriari2016,
  author  = {Shahriari, Bobak and Swersky, Kevin and Wang, Ziyu and Adams, Ryan P. and de Freitas, Nando},
  title   = {Taking the human out of the loop: A review of {B}ayesian optimization},
  journal = {Proc. IEEE},
  volume  = {104},
  number  = {1},
  pages   = {148--175},
  year    = {2016},
  doi     = {10.1109/JPROC.2015.2494218}
}

@inproceedings{snoek2012,
  author    = {Snoek, Jasper and Larochelle, Hugo and Adams, Ryan P.},
  title     = {Practical {B}ayesian optimization of machine learning algorithms},
  booktitle = {Proc. Adv. Neural Inf. Process. Syst. (NeurIPS)},
  volume    = {25},
  pages     = {2951--2959},
  year      = {2012}
}

@book{rasmussen2006,
  author    = {Rasmussen, Carl Edward and Williams, Christopher K. I.},
  title     = {Gaussian Processes for Machine Learning},
  publisher = {MIT Press},
  address   = {Cambridge, MA, USA},
  year      = {2006}
}

@inproceedings{srinivas2010,
  author    = {Srinivas, Niranjan and Krause, Andreas and Kakade, Sham M. and Seeger, Matthias},
  title     = {{G}aussian process optimization in the bandit setting: No regret and experimental design},
  booktitle = {Proc. 27th Int. Conf. Mach. Learn. (ICML)},
  pages     = {1015--1022},
  year      = {2010}
}

@article{wang2016rembo,
  author  = {Wang, Ziyu and Hutter, Frank and Zoghi, Masrour and Matheson, David and de Freitas, Nando},
  title   = {{B}ayesian optimization in a billion dimensions via random embeddings},
  journal = {J. Artif. Intell. Res.},
  volume  = {55},
  pages   = {361--387},
  year    = {2016},
  doi     = {10.1613/jair.4806}
}

@inproceedings{eriksson2019turbo,
  author    = {Eriksson, David and Pearce, Michael and Gardner, Jacob and Turner, Ryan D. and Poloczek, Matthias},
  title     = {Scalable global optimization via local {B}ayesian optimization},
  booktitle = {Proc. Adv. Neural Inf. Process. Syst. (NeurIPS)},
  volume    = {32},
  year      = {2019}
}

@inproceedings{eriksson2021saasbo,
  author    = {Eriksson, David and Jankowiak, Martin},
  title     = {High-dimensional {B}ayesian optimization with sparse axis-aligned subspaces},
  booktitle = {Proc. 37th Conf. Uncertainty Artif. Intell. (UAI)},
  pages     = {493--503},
  year      = {2021}
}

@inproceedings{papenmeier2022baxus,
  author    = {Papenmeier, Leonard and Nardi, Luigi and Poloczek, Matthias},
  title     = {Increasing the scope as you learn: Adaptive {B}ayesian optimization in nested subspaces},
  booktitle = {Proc. Adv. Neural Inf. Process. Syst. (NeurIPS)},
  volume    = {35},
  year      = {2022}
}

@book{constantine2015,
  author    = {Constantine, Paul G.},
  title     = {Active Subspaces: Emerging Ideas for Dimension Reduction in Parameter Studies},
  publisher = {SIAM},
  address   = {Philadelphia, PA, USA},
  year      = {2015},
  doi       = {10.1137/1.9781611973860}
}

@article{knowles2006parego,
  author  = {Knowles, Joshua},
  title   = {{ParEGO}: A hybrid algorithm with on-line landscape approximation for expensive multiobjective optimization problems},
  journal = {IEEE Trans. Evol. Comput.},
  volume  = {10},
  number  = {1},
  pages   = {50--66},
  year    = {2006},
  doi     = {10.1109/TEVC.2005.851274}
}

@inproceedings{daulton2020qehvi,
  author    = {Daulton, Samuel and Balandat, Maximilian and Bakshy, Eytan},
  title     = {Differentiable expected hypervolume improvement for parallel multi-objective {B}ayesian optimization},
  booktitle = {Proc. Adv. Neural Inf. Process. Syst. (NeurIPS)},
  volume    = {33},
  pages     = {9851--9864},
  year      = {2020}
}

@inproceedings{daulton2021qnehvi,
  author    = {Daulton, Samuel and Balandat, Maximilian and Bakshy, Eytan},
  title     = {Parallel {B}ayesian optimization of multiple noisy objectives with expected hypervolume improvement},
  booktitle = {Proc. Adv. Neural Inf. Process. Syst. (NeurIPS)},
  volume    = {34},
  pages     = {2187--2200},
  year      = {2021}
}

@inproceedings{ament2023logei,
  author    = {Ament, Sebastian and Daulton, Samuel and Eriksson, David and Balandat, Maximilian and Bakshy, Eytan},
  title     = {Unexpected improvements to expected improvement for {B}ayesian optimization},
  booktitle = {Proc. Adv. Neural Inf. Process. Syst. (NeurIPS)},
  volume    = {36},
  year      = {2023}
}

@article{zitzler1999,
  author  = {Zitzler, Eckart and Thiele, Lothar},
  title   = {Multiobjective evolutionary algorithms: A comparative case study and the strength {P}areto approach},
  journal = {IEEE Trans. Evol. Comput.},
  volume  = {3},
  number  = {4},
  pages   = {257--271},
  year    = {1999},
  doi     = {10.1109/4235.797969}
}

@inproceedings{gardner2014,
  author    = {Gardner, Jacob R. and Kusner, Matt J. and Xu, Zhixiang and Weinberger, Kilian Q. and Cunningham, John P.},
  title     = {{B}ayesian optimization with inequality constraints},
  booktitle = {Proc. 31st Int. Conf. Mach. Learn. (ICML)},
  pages     = {937--945},
  year      = {2014}
}

@inproceedings{sui2015safeopt,
  author    = {Sui, Yanan and Gotovos, Alkis and Burdick, Joel W. and Krause, Andreas},
  title     = {Safe exploration for optimization with {G}aussian processes},
  booktitle = {Proc. 32nd Int. Conf. Mach. Learn. (ICML)},
  pages     = {997--1005},
  year      = {2015}
}

@article{berkenkamp2023,
  author  = {Berkenkamp, Felix and Krause, Andreas and Schoellig, Angela P.},
  title   = {{B}ayesian optimization with safety constraints: Safe and automatic parameter tuning in robotics},
  journal = {Mach. Learn.},
  volume  = {112},
  pages   = {3713--3747},
  year    = {2023},
  doi     = {10.1007/s10994-021-06019-1}
}

@inproceedings{eriksson2021scbo,
  author    = {Eriksson, David and Poloczek, Matthias},
  title     = {Scalable constrained {B}ayesian optimization},
  booktitle = {Proc. 24th Int. Conf. Artif. Intell. Statist. (AISTATS)},
  pages     = {730--738},
  year      = {2021}
}

@inproceedings{balandat2020botorch,
  author    = {Balandat, Maximilian and Karrer, Brian and Jiang, Daniel R. and Daulton, Samuel and Letham, Benjamin and Wilson, Andrew Gordon and Bakshy, Eytan},
  title     = {{BoTorch}: A framework for efficient {M}onte-{C}arlo {B}ayesian optimization},
  booktitle = {Proc. Adv. Neural Inf. Process. Syst. (NeurIPS)},
  volume    = {33},
  pages     = {21524--21538},
  year      = {2020}
}

@article{dallaman2014,
  author  = {Dalla Man, Chiara and Micheletto, Francesco and Lv, Dayu and Breton, Marc and Kovatchev, Boris and Cobelli, Claudio},
  title   = {The {UVA/PADOVA} type 1 diabetes simulator: New features},
  journal = {J. Diabetes Sci. Technol.},
  volume  = {8},
  number  = {1},
  pages   = {26--34},
  year    = {2014},
  doi     = {10.1177/1932296813514502}
}

@article{kovatchev2009,
  author  = {Kovatchev, Boris P. and Breton, Marc and Dalla Man, Chiara and Cobelli, Claudio},
  title   = {In silico preclinical trials: A proof of concept in closed-loop control of type 1 diabetes},
  journal = {J. Diabetes Sci. Technol.},
  volume  = {3},
  number  = {1},
  pages   = {44--55},
  year    = {2009},
  doi     = {10.1177/193229680900300106}
}

@misc{xie2018simglucose,
  author       = {Xie, Jinyu},
  title        = {Simglucose: A {T}ype-1 diabetes simulator implemented in {P}ython},
  year         = {2018},
  howpublished = {GitHub repository},
  url          = {https://github.com/jxx123/simglucose}
}

@article{battelino2019,
  author  = {Battelino, Tadej and Danne, Thomas and Bergenstal, Richard M. and others},
  title   = {Clinical targets for continuous glucose monitoring data interpretation: Recommendations from the international consensus on time in range},
  journal = {Diabetes Care},
  volume  = {42},
  number  = {8},
  pages   = {1593--1603},
  year    = {2019},
  doi     = {10.2337/dci19-0028}
}

@article{burdick2004,
  author  = {Burdick, Joanne and Chase, H. Peter and Slover, Robert H. and Knievel, Kristen and Scrimgeour, Laura and Maniatis, Alexandra K. and Klingensmith, Georgeanna J.},
  title   = {Missed insulin meal boluses and elevated hemoglobin {A1c} levels in children receiving insulin pump therapy},
  journal = {Pediatrics},
  volume  = {113},
  number  = {3},
  pages   = {e221--e224},
  year    = {2004},
  doi     = {10.1542/peds.113.3.e221}
}

@incollection{deb2005dtlz,
  author    = {Deb, Kalyanmoy and Thiele, Lothar and Laumanns, Marco and Zitzler, Eckart},
  title     = {Scalable test problems for evolutionary multiobjective optimization},
  booktitle = {Evolutionary Multiobjective Optimization},
  publisher = {Springer},
  address   = {London, U.K.},
  pages     = {105--145},
  year      = {2005}
}

@inproceedings{marling2020ohio,
  author    = {Marling, Cindy and Bunescu, Razvan},
  title     = {The {OhioT1DM} dataset for blood glucose level prediction: Update 2020},
  booktitle = {Proc. 5th Int. Workshop Knowl. Discov. Healthcare Data (KDH), CEUR Workshop Proc.},
  volume    = {2675},
  pages     = {71--74},
  year      = {2020}
}

@article{mckay1979lhs,
  author  = {McKay, M. D. and Beckman, R. J. and Conover, W. J.},
  title   = {A comparison of three methods for selecting values of input variables in the analysis of output from a computer code},
  journal = {Technometrics},
  volume  = {21},
  number  = {2},
  pages   = {239--245},
  year    = {1979},
  doi     = {10.2307/1268522}
}

@article{wilcoxon1945,
  author  = {Wilcoxon, Frank},
  title   = {Individual comparisons by ranking methods},
  journal = {Biometrics Bull.},
  volume  = {1},
  number  = {6},
  pages   = {80--83},
  year    = {1945},
  doi     = {10.2307/3001968}
}

@article{holm1979,
  author  = {Holm, Sture},
  title   = {A simple sequentially rejective multiple test procedure},
  journal = {Scand. J. Statist.},
  volume  = {6},
  number  = {2},
  pages   = {65--70},
  year    = {1979}
}

@article{pedregosa2011,
  author  = {Pedregosa, Fabian and others},
  title   = {Scikit-learn: Machine learning in {P}ython},
  journal = {J. Mach. Learn. Res.},
  volume  = {12},
  pages   = {2825--2830},
  year    = {2011}
}

@inproceedings{paszke2019,
  author    = {Paszke, Adam and others},
  title     = {{PyTorch}: An imperative style, high-performance deep learning library},
  booktitle = {Proc. Adv. Neural Inf. Process. Syst. (NeurIPS)},
  volume    = {32},
  pages     = {8024--8035},
  year      = {2019}
}

@article{breiman2001,
  author  = {Breiman, Leo},
  title   = {Random forests},
  journal = {Mach. Learn.},
  volume  = {45},
  number  = {1},
  pages   = {5--32},
  year    = {2001},
  doi     = {10.1023/A:1010933404324}
}

@inproceedings{guo2017calibration,
  author    = {Guo, Chuan and Pleiss, Geoff and Sun, Yu and Weinberger, Kilian Q.},
  title     = {On calibration of modern neural networks},
  booktitle = {Proc. 34th Int. Conf. Mach. Learn. (ICML)},
  pages     = {1321--1330},
  year      = {2017}
}

@article{brier1950,
  author  = {Brier, Glenn W.},
  title   = {Verification of forecasts expressed in terms of probability},
  journal = {Monthly Weather Rev.},
  volume  = {78},
  number  = {1},
  pages   = {1--3},
  year    = {1950}
}

@article{saito2015pr,
  author  = {Saito, Takaya and Rehmsmeier, Marc},
  title   = {The precision-recall plot is more informative than the {ROC} plot when evaluating binary classifiers on imbalanced datasets},
  journal = {PLoS ONE},
  volume  = {10},
  number  = {3},
  pages   = {e0118432},
  year    = {2015},
  doi     = {10.1371/journal.pone.0118432}
}

\end{document}